%% file: main.tex
\pdfoutput=1
\PassOptionsToPackage{headheight=41pt,headsep=0pt}{geometry}
\documentclass{arxiv_article}
\usepackage{amsmath,amssymb,longtable,xspace}
\microtypesetup{expansion=false}

\titlespacing*{\section}{0pt}{12pt plus 2pt minus 1pt}{5pt}
\titlespacing*{\subsection}{0pt}{9pt plus 2pt minus 1pt}{3pt}
\graphicspath{{figures/}}
\newcommand{\method}{CurrentDojo\xspace}
\newcommand{\paperkeywords}{Humanoid Robots, Dexterous Hands, Real-Robot Benchmarking}

\hypersetup{
  pdfkeywords={\paperkeywords},
  pdftitle={Tabletop Benchmarks Hide the Gap: Evaluating Frontier LLMs on Real Humanoids and Dexterous Hands},
  pdfauthor={CurrentRobotics Research Team}
}

\title{Tabletop Benchmarks Hide the Gap:\\Evaluating Frontier LLMs on Real Humanoids and Dexterous Hands}

\contribution[*]{Equal Contribution}
\contribution[\dagger]{Corresponding Author}
\author{Current Robotics Research Team: Yaxuan Li$^{*}$, Yefei Chen$^{*}$, Zhongyi Zhou$^{*}$, Yu Chen, Chenguang Cui, Jinming Li, Junjie Wen, Yichen Zhu$^{\dagger}$}

\abstract{\input{sections/00_abstract}}
\checkdata[Website]{\url{https://current-robotics.com/currentdojo}}
\checkdata[Keywords]{\paperkeywords}
\date{December 7, 2026}

\teaser{
  \begin{center}
    \captionsetup{type=figure}
    \includegraphics[width=0.94\linewidth]{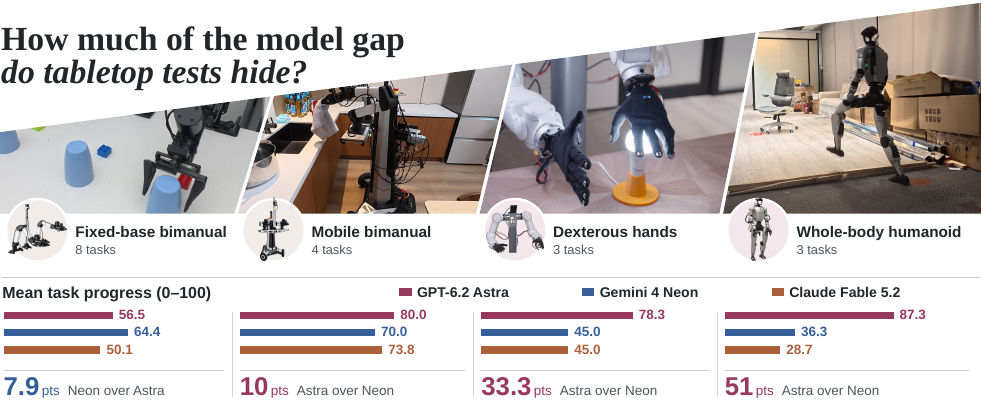}
    \label{fig:teaser}
  \end{center}
}

\begin{document}
\maketitle
\clearpage

\input{sections/01_introduction}
\input{sections/02_related_work}
\input{sections/03_framework}
\input{sections/04_results}
\input{sections/analysis}
\input{sections/06_conclusion}

\clearpage
\FloatBarrier
\bibliographystyle{plainnat}
\bibliography{references}

\clearpage
\appendix
\renewcommand{\thesubsection}{\arabic{subsection}}
\titleformat{\section}{\sectionfont\sffamily\bfseries\color{themeblue}}{\appendixname}{0.6em}{}
\input{sections/appendix}

\end{document}

%% file: sections/00_abstract.tex
Frontier LLMs can control robots directly through visual reasoning and tool use. Existing real-robot evaluations, however, largely focus on gripper-based tabletop tasks, where frontier models achieve comparable performance. Outside this setting, robots may need to move and adjust their viewpoint to see and reach objects. Humanoids must coordinate their steps and posture with reaching, while dexterous hands must establish and maintain appropriate finger contacts during manipulation. To reveal capability differences that tabletop evaluations may overlook,
we introduce \method, the first real-robot benchmark to compare frontier LLMs on whole-body humanoid control and high-DoF hand manipulation.

\method comprises 18 tasks across four robot platforms, spanning six capabilities: instruction following, active perception, loco-manipulation, terrain traversal, dexterous manipulation, and tool use. 
We evaluate eight frontier LLMs in over 1,000 scored trials. On the fixed-base bimanual robot, scores remain relatively close, with Gemini 4 Neon leading at 64.4\% mean progress. In contrast, humanoid and dexterous-hand tasks are more discriminative, with model scores spanning 59 points on the humanoid and Astra ranking first on every task across both embodiments. Consistent with these task-level results, terrain traversal, active perception, and dexterous manipulation distinguish models more clearly than instruction following. 

We therefore envision \method as a benchmark for tracking progress toward embodied general intelligence and guiding future research.

%% file: sections/01_introduction.tex
\section{Introduction}
\label{sec:intro}

Frontier LLMs are increasingly being used as robot agents, taking visual observations and choosing actions to carry out tasks in the physical world. Their ability to interpret instructions and reason over images makes them promising candidates for general-purpose robot control. Assessing this potential requires understanding not only what individual models can accomplish, but also how their capabilities differ across physical tasks and robot embodiments.

Recent work has begun to evaluate frontier LLMs across a growing range of robotic tasks. In simulation, models have been used to choose end-effector poses and gripper commands without robot-specific fine-tuning~\cite{espinola2026reasoning}. Studies have compared models across manipulation tasks~\cite{huang2026robocoliseum,zhang2026unexpected}, traced failures to individual actions~\cite{du2026agentrobocritic}, and examined how control tools affect performance~\cite{wang2026justrua,fu2026capx}. Simulation benchmarks have also expanded to embodiments such as humanoids and dexterous hands~\cite{yang2026robotworld}.

On real hardware, however, comparisons between frontier models have largely relied on gripper-equipped arms performing tabletop tasks~\cite{nguyen2026robocolosseum}. 
These evaluations have shown that models can interpret instructions and guide manipulation, but the fixed base and simple gripper constrain the range of physical decisions they must make. Outside this setting, a robot may need to move and adjust its height before it can reach an object. Where it positions itself also determines what its cameras can see, making viewpoint selection part of the task. A humanoid must additionally coordinate its steps and body posture with its reach, while a dexterous hand must establish and maintain appropriate finger contacts to manipulate an object.

Each of these settings places new demands on how the model perceives the world and directs the robot’s actions. This raises a fundamental question:
\textbf{\textit{How much of the gap between frontier LLMs remains hidden when they are evaluated only on tabletop manipulation?}}

We introduce \textbf{\method}, a real-robot benchmark for comparing frontier LLMs across a whole-body humanoid, dexterous hands, and fixed-base and mobile bimanual robots.
Our shared harness executes robot-specific motion commands and returns fresh observations after each call.
We vary instructions, objects, and layouts to test instruction following, active perception, loco-manipulation, terrain traversal, and dexterous manipulation.
To our best knowledge, \method is the first real-robot benchmark to compare frontier LLMs on both whole-body humanoid tasks and high-DoF dexterous-hand tasks.

\begin{figure}[!htb]
  \centering
  \includegraphics[width=0.98\linewidth]{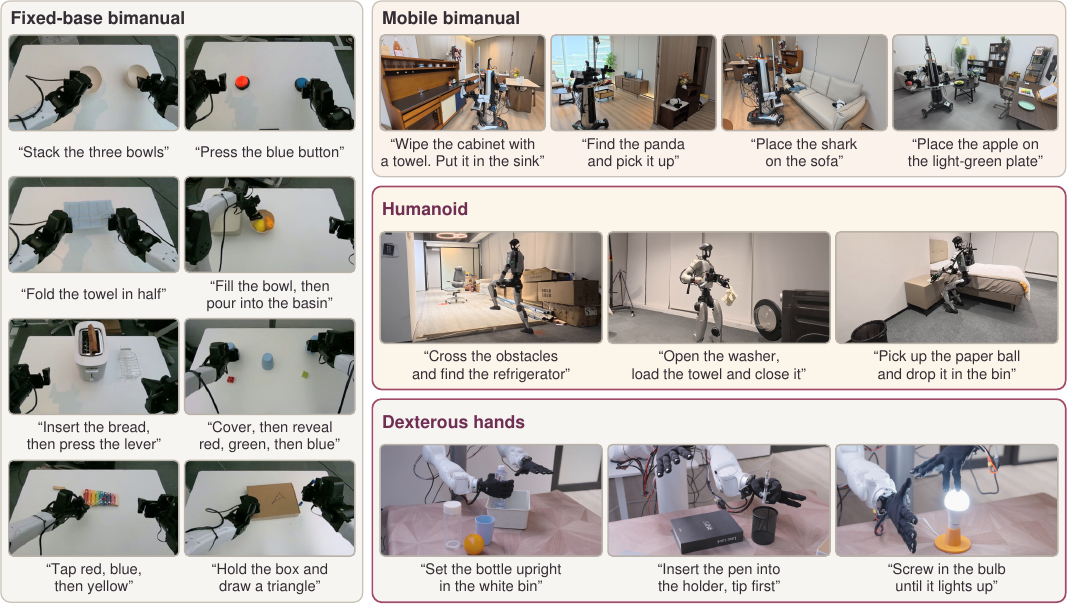}
  \caption{\textbf{\method includes 18 real-world tasks across four robot platforms.}}
  \label{fig:tasks}
  \vspace{10pt}
\end{figure}

Our main findings are as follows.
\begin{itemize}
\item \textbf{Model Rankings Shift Across Embodiments.}
Gemini 4 Neon leads GPT-6.2 Astra on the tabletop arms, with mean progress of 64.4 versus 56.5. The ranking reverses on the humanoid, where GPT-6.2 Astra scores 87.3 versus Gemini 4 Neon's 36.3, and on the dexterous hands, where GPT-6.2 Astra scores 78.3 versus 45.0. GPT-6.2 Astra leads on each of the three humanoid tasks and each of the three dexterous-hand tasks.

\item \textbf{Tabletop tasks understate differences between models, while dexterous manipulation and terrain traversal reveal larger gaps in physical control.}
The three models achieve relatively close results on the fixed-base tabletop tasks, with mean progress ranging from 50.1 to 64.4 out of 100.
Many steps in these tasks call for simple motions that can be specified with low-dimensional control commands, allowing the models to rely largely on their strengths in language understanding and visual reasoning.
All three score highly on instruction following (96.7--98.6 out of 100), but their performance diverges on dexterous manipulation and terrain traversal.
GPT-6.2 Astra inserts the pen into its holder in 80\% of trials, compared with 20\% for Claude Fable 5.2 and 0\% for Gemini 4 Neon.
On the terrain course, all three cross the initial board, but only GPT-6.2 Astra stops at the refrigerator as instructed.

\item \textbf{Models Show Different Strengths and Weaknesses Across Atomic Skills.}
Neon led on several tabletop skills, Fable excelled at carrying objects with the mobile robot, and Astra stood out for humanoid pickup and dexterous-hand alignment.
Fable and Astra were similarly reliable on mobile \emph{Carry}, but Astra completed \emph{Place} more often.
The clearest contrast was in \emph{Pick Up}.
On the tabletop, all three models performed reliably, with fewer than eight percentage points separating their success rates.
On the humanoid, where grasping required coordinated posture and reach, Astra remained reliable and the gap widened to 75 percentage points.
\end{itemize}

%% file: sections/02_related_work.tex
\section{Related Work}
\label{sec:related-work}

\noindent\textbf{LLMs for Robot Control.}
Robot-use agents enable LLMs to perform closed-loop robot control without additional robot-specific training~\cite{wang2026justrua,zhang2026unexpected}.
One line of work focuses on applying LLM capabilities to robot control through semantic interfaces in Show-Harness~\cite{chen2026showharness} and programmatic action composition in PyRUA-Lean~\cite{si2026pyrualean}.
Another focuses on providing spatial and temporal context for decision-making through geometric perception in Robo-Harness~K1~\cite{li2026roboharnessk1} and interaction history and feedback in JustRUA~\cite{wang2026justrua}.
A complementary direction explores the accumulation of reusable experience, with RPG acquiring skills through practice in simulation~\cite{wang2026rpg}.
Building on these directions, \method develops a shared harness for comparing LLMs across heterogeneous real robots.
It provides embodiment-specific control interfaces, maintains memory through recent observations and a running trial summary, and applies safety safeguards during physical execution.

\noindent\textbf{Benchmarking LLMs for Robot Control.}
As frontier LLMs gain attention for robot control, systematic real-world evaluation across embodiments becomes increasingly urgent.
EmbodiedBench~\cite{yang2025embodiedbench}, RobotWorld~\cite{yang2026robotworld}, AA-Robotics-Sim~\cite{aa2026roboticssim}, and Vals AI's Robo-bench~\cite{vals2026robobench} evaluate LLMs in simulation across tasks and embodiments, with Robo-bench also accounting for reasoning latency.
RoboDojo combines simulated and real-robot evaluation~\cite{chen2026robodojo}.
On real robots, AA-Robotics~\cite{aa2026robotics}, RoboDojo-RC~\cite{machcha2026robodojorc}, Ember-0~\cite{xdof2026ember}, RoboColosseum~\cite{nguyen2026robocolosseum}, and Mecka's WetLabs Benchmark~\cite{gajarla2026wetlabs} compare LLMs primarily on gripper-equipped arms.
SenseNova extends evaluation to the G1 humanoid and Wuji hands, but tests only GPT-6~Astra on a narrow range of relatively simple tasks~\cite{sensenova2026embodied}.
It remains unclear how well LLMs can control real humanoid robots and dexterous hands.
\method conducts all scored evaluations on physical robots and, to our knowledge, is the first benchmark to compare LLMs head-to-head on both a real whole-body humanoid and high-DoF dexterous hands, alongside fixed-base and mobile bimanual robots.
Its tasks cover terrain traversal, loco-manipulation, and dexterous manipulation, three capabilities that prior robotics benchmarks for LLMs have yet to evaluate together across models on real hardware.

%% file: sections/03_framework.tex
\section{Benchmark}
\label{sec:benchmark}

\begin{table}[tb]
  \centering
  \caption{\textbf{Degrees of freedom, end effectors, and mobility vary by platform.}}
  \label{tab:robot_embodiments}
  \small
  \setlength{\tabcolsep}{3pt}
  \begin{tabular*}{\textwidth}{@{\extracolsep{\fill}}llllll@{}}
    \toprule
    \textbf{Embodiment} & \textbf{Platform} &
    \textbf{End effector (per arm)} &
    \textbf{DoF} &
     \textbf{Locomotion} & \textbf{Lift} \\
    \midrule
    Whole-body humanoid & Unitree G1  &
    Parallel gripper & 31 & Bipedal & / \\
    Dexterous hands & Tianji M6S   &
    Wuji hand & 54 &  / & / \\
    Fixed-base bimanual & YAM &
    Parallel gripper & 14 & / & / \\
    Mobile bimanual & YAM &
    Parallel gripper & 17 & Wheeled base & Vertical \\
    \bottomrule
  \end{tabular*}
\end{table}

We evaluate four robot embodiments that differ in their arms, end effectors, and mobility (Table~\ref{tab:robot_embodiments}).

\subsection{Capability Definitions}
\label{sec:capability-design}
We evaluate the following six capabilities.

\begin{itemize}
  \item \textbf{Instruction following.}
  The agent follows the instruction's constraints on object choice, spatial relations, and action order.
  \item \textbf{Active perception.}
  The agent changes the robot's viewpoint to gather information that guides an action or verifies its outcome.
  \item \textbf{Loco-manipulation.}
  The robot coordinates locomotion and body posture with arm and hand movements to manipulate an object.
  \item \textbf{Terrain traversal.}
  The robot adapts its movements to uneven ground and obstacles while maintaining balance.
  \item \textbf{Dexterous manipulation.}
  The robot coordinates finger contacts and wrist motion to control an object's position and orientation precisely.
  \item \textbf{Tool use.}
  The agent directs the robot to grasp, orient, and operate a tool to produce the intended effect on a target.
\end{itemize}

\subsection{Agent Harness Loop.}
\label{sec:agent-harness}

Our harness runs the interaction loop between the model and the robot.
It executes the actions the model requests through the robot's control
interface and returns observations
and execution feedback for the model's next decision. 

On the physical robot, each model uses the current camera views and measured robot state to select an action or action sequence, drawing on the skill when it is available. The harness executes the requested motions under the safeguards described below and returns fresh views, measured state, and execution status. These observations guide the next decision: the model can proceed if the grasp holds, adjust its approach and retry if the object slips, or stop. This loop continues until the trial ends.

\noindent\textbf{Control Interfaces.}
A control interface defines what the model can request and how the robot's controllers execute its motion targets.
We expose quantities the model must choose from the scene, such as where to grasp, how to shape the hand, and where to stand for a reach.
The model can also request a new observation or end the trial.
\begin{itemize}
  \item \textbf{Fixed-base bimanual robot.}
  The model specifies a target end-effector pose and gripper opening
  for one or both arms. Target positions are relative to each arm's base.

  \item \textbf{Mobile bimanual robot.}
  The model uses the same arm commands and can also specify an absolute
  lift height, a relative base displacement, and a change in heading.

  \item \textbf{Dexterous-hand robot.}
  The model controls wrist pose and hand shape independently. For either
  hand, it can specify a wrist pose in the robot base frame and set the
  20 finger-joint angles individually or select a preset hand shape.

  \item \textbf{Whole-body humanoid.}
  The model can combine walking velocity, pelvis height, and
  pelvis-relative wrist poses in one timed command to coordinate stance
  and reach. It can also specify a footstep plan. SONIC executes the
  resulting motions through whole-body tracking~\cite{luo2025sonic}.
\end{itemize}

\noindent\textbf{Tool sequencing.}
When each motion requires a separate model call, the robot must wait after every motion for the model to process a new observation, select a tool, and specify its arguments. These waits accumulate within a time-limited trial, leaving less time to execute motions or recover from a failed attempt.
Therefore, we let the model specify a sequence of motions in one response whenever it can choose their tools and arguments from the current observation. The model is allowed to pass an ordered list of targets to the same motion tool in a single call.
On interfaces that support multiple tool calls per response, the model can also select different tools and supply the arguments for each. Our harness executes both kinds of sequences in the order the model specifies.

\noindent\textbf{Memory between decisions.}
Each standard trial starts with a fresh conversation.
At each decision, the model sees the two most recent sets of camera views alongside a running text summary of the trial. After each step,
the harness updates the summary with what the model observed, the action it requested, and the execution feedback it received. This lets
the model compare consecutive views while keeping track of earlier attempts.

\noindent\textbf{Execution safeguards.} We designed our harness to minimize intervention in the model’s task-level decisions. Our harness only intervenes at the control level when executing a command risks damaging the robot itself. For embodiments with bimanual arms, we clip arm joint angles to their permitted ranges. On the humanoid, excessive body tilt or motor overheating can end a trial.
For the mobile YAM base, a safeguard also remains active between model decisions: the base controller issues a zero-velocity command if odometry shows insufficient progress toward the target despite continued motion commands.

\subsection{Evaluation Protocol}
\label{sec:setup}
\noindent\textbf{Models.}
We evaluate GPT-6.2 Astra, Claude Fable~5.2, and Gemini~4 Neon on all four embodiments, usually at high reasoning effort.
Additional models include GPT-6.2 Sol, Gemini~4 Hydrogen, Carbon, and Argon, and Claude Opus~5.5.

\smallskip\noindent\textbf{Scoring.}
\label{sec:scoring}
Section~\ref{app:task-scoring} of the appendix lists task goals and required action sequences. Completion earns 1 (100 points). Partial credit depends on the highest qualifying milestone reached.
We score timeouts from the final state and average success and progress over scored trials or goals. Fixed-base results include selected trials with a final score after an interruption. For the other embodiments we exclude equipment failures.

\smallskip\noindent\textbf{Inference efficiency.}
For fixed-base and mobile tasks, we time successful model responses and use trials with complete billing records to compute cost from provider charges or token usage at the applicable service tier.
On the dexterous hand, we time turns completed on the first request and price reported tokens.

%% file: sections/04_results.tex
\section{Experiments}
\label{sec:results}
\begin{figure}[!tb]
  \centering
  \includegraphics[width=\linewidth]{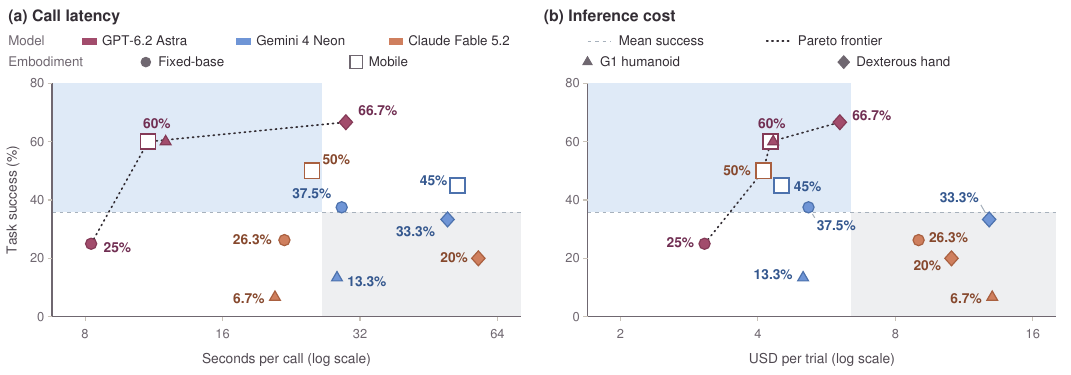}
  \caption{\textbf{GPT-6.2~Astra has the shortest mean call latency and the lowest mean inference cost per trial overall.} Each point represents one model on one embodiment, with tasks weighted equally. We plot full success rate against mean latency per model call in (a) and mean inference cost per trial in (b).}
  \label{fig:results-overview}
\end{figure}
\subsection{Research Questions}
Models in each condition share the same sensors and controls. Each chooses its own actions, so we can compare both what it accomplishes and how it gets there.

\noindent\textbf{RQ1.} On shared tasks within each embodiment, how do success rate, mean progress, inference cost per trial, and latency per call vary by model?

\noindent\textbf{RQ2.} Across embodiments, how do models compare on tasks that probe the capabilities in Sec.~\ref{sec:capability-design}?

\noindent\textbf{RQ3.} Across embodiments, what do different models consistently do well, and where do they tend to make similar errors?

\subsection{Overall Performance and Efficiency}

Across the 18 equally weighted tasks on four embodiments (Fig.~\ref{fig:overall-performance}), GPT-6.2~Astra had the highest full success rate (45.6\%) and mean progress score (70.5 out of 100). Neon ranked second on both measures (34.4\% and 57.8 points), followed by Fable (27.2\% and 50.9 points).

GPT-6.2~Astra also had the shortest mean call latency (13.1\,s) and the lowest inference cost (\$4.03 per trial). Fable's calls were faster than Neon's (28.5 vs.\ 37.7\,s), but its trials cost more (\$8.85 vs.\ \$6.27). GPT-6.2~Astra had the shortest mean call latency on all four embodiments and the lowest cost per trial on three, with Fable costing slightly less on the mobile bimanual robot (Fig.~\ref{fig:results-overview}).

\input{sections/04_results_figures}

\subsection{Results by Embodiment}

\noindent\textbf{Fixed-base bimanual manipulation.}
Gemini~4 Neon led in mean progress (64.4\%) and full success rate (37.5\%), ranking first or joint first in progress on five tasks.
However, Neon averaged 3.1 times as much active robot time per trial as GPT-6.2~Astra.
On pack-and-pour and toaster loading, two tasks with very low success rates, GPT-6.2~Astra, Neon, and Fable were more successful at grasping objects. The harder part was getting each object into the right position and orientation for the next step. Section~\ref{app:task-results} of the appendix reports per-task success and progress for each model by embodiment.

\begin{figure}[!tb]
  \centering
  \includegraphics[width=\textwidth]{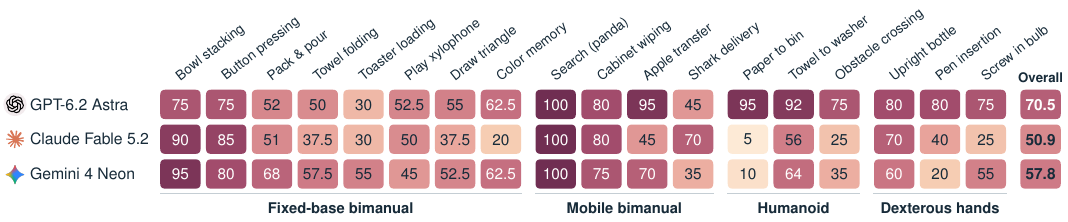}
  \caption{\textbf{GPT-6.2~Astra leads on every humanoid and dexterous-hand task.} Rows show mean progress (\% of full credit) for GPT-6.2 Astra, Claude Fable~5.2, and Gemini~4 Neon on all 18 tasks. Pack-and-pour uses the wood-grain setup. Mobile cells average scored goals. Overall gives equal weight to the eight fixed-base, four mobile, three humanoid and three dexterous-hand tasks.}
  \label{fig:scores-by-embodiment}
\end{figure}

\smallskip\noindent\textbf{Mobile bimanual manipulation.}
\label{sec:exp-mobile}
Of the three models tested on all four embodiments, GPT-6.2~Astra had the highest completion rate and mean progress on the mobile tasks. Their completion rates differed most on apple transfer, with GPT-6.2~Astra at 80\% and Neon and Fable each at 40\%. Moving the apple between tables required the robot to adjust its base position and lift height.
In panda search, the robot was asked to find and pick up the toy, changing viewpoint whenever the panda was out of sight. Each of the three models earned full credit on all five goals by finding the panda on every required search (Fig.~\ref{fig:scores-by-embodiment}).
Cabinet wiping required several actions in order, and each of the three completed the full sequence in 40\% of scored goals.
Delivering the shark to the sofa required a stable grasp while driving, and Fable made the most progress on average.

\smallskip\noindent\textbf{Whole-body humanoid.}
\label{sec:exp-boundary}
GPT-6.2~Astra had the highest mean progress on all three G1 tasks (Fig.~\ref{fig:scores-by-embodiment}). All three models showed basic loco-manipulation by carrying a towel from the bed and placing it in the washer.
Terrain traversal proved harder. All three crossed the low board. They then had to round a chair, pass through a doorway, and locate the refrigerator. Only GPT-6.2~Astra stopped there as instructed.

The clearest difference in whole-body coordination appeared when the G1 crouched to grasp a paper ball. Only GPT-6.2~Astra lifted it, checking its grip with the wrist camera before standing and placing it in the bin. In replays, Neon's open gripper knocked the ball off the stool, while the ball slipped from Fable's off-center grasp.

\smallskip\noindent\textbf{Dexterous hands.}
\label{sec:exp-hands}
GPT-6.2~Astra also led on the Wuji hand, with 78.3\% mean progress against 45.0\% for both Fable and Neon (Fig.~\ref{fig:scores-by-embodiment}). The gap grew with the precision the task demanded. Every model could place a bottle upright in a bin. Inserting a pen after picking it up, however, only GPT-6.2~Astra did reliably, while Neon repeatedly judged its grasp secure before the pen slipped.

%% file: sections/04_results_figures.tex
\begin{figure}[!tb]
  \centering
  \captionsetup[subfigure]{position=top,justification=raggedright,singlelinecheck=false,skip=2pt}
  \setlength{\tabcolsep}{0pt}
  \begin{tabular*}{\linewidth}{@{\extracolsep{\fill}}m{0.54\linewidth}m{0.44\linewidth}@{}}
    \subcaption{Overall performance\label{fig:overall-performance}} &
    \subcaption{Performance by capability\label{fig:capability-radar}} \\
    \includegraphics[width=\linewidth]{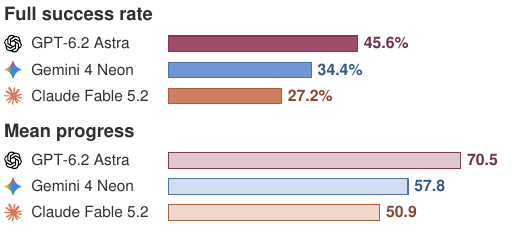} &
    \includegraphics[width=\linewidth]{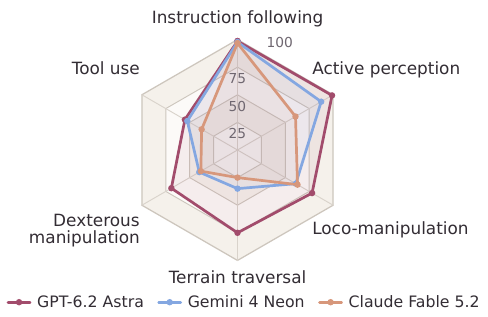}
  \end{tabular*}
  \caption{\textbf{GPT-6.2~Astra leads in full success rate, mean progress, and all six capability scores.} Panel (a) ranks models by full success rate across 18 equally weighted tasks. Panel (b) shows ratings for instruction following and active perception and mean task progress for the other four capabilities. Ratings and mean progress are on a 0--100 scale.}
  \label{fig:performance-and-capabilities}
\end{figure}

%% file: sections/analysis.tex
\section{Analysis}
\label{sec:analysis}

\subsection{Where Performance Diverges}
\label{sec:capability-analysis}
Among the three models evaluated on every platform, the gap between the highest and lowest mean progress scores is 14 points on the fixed-base arms, 33 on the dexterous hands, and 59 on the humanoid (Fig.~\ref{fig:scores-by-embodiment}). To identify which capabilities distinguish the models (RQ2), we examine how far each model progresses within a task.

\begin{itemize}
  \item \textbf{Instruction following.}
  Ratings ranged from 96.7 to 98.6 out of 100 (Fig.~\ref{fig:capability-radar}). The models could draw on their vision-language skills to identify the requested object and on knowledge of its everyday use to choose a first action.

  \item \textbf{Active perception.}
  All three models changed viewpoints to find the target. Across tasks, active-perception ratings were 98.9 out of 100 for GPT-6.2~Astra, 87.5 for Neon, and 60.7 for Fable. In one bulb trial, GPT-6.2~Astra turned a wrist camera to see the fingertips and the glass rim together before grasping.

  \item \textbf{Loco-manipulation.}
  All three models could guide the Unitree G1 humanoid from the bed to the washer while it carried a towel. When precise alignment mattered, GPT-6.2~Astra more reliably coordinated stance and reach.

  \item \textbf{Terrain traversal.}
  All three models guided the G1 over a board. They chose when to step and which foot to lead with, and the controller generated the step from depth measurements. Beyond the board, they had to adjust the robot's heading as it rounded a chair and passed through a doorway. Only GPT-6.2~Astra stopped as instructed in front of the refrigerator. Mean progress on the full route was 75 points for GPT-6.2~Astra and 25--35 for the other two models.

  \item \textbf{Dexterous manipulation.}
 Mean progress across dexterous manipulation tasks was 69.2 out of 100 for GPT-6.2~Astra, 40.0 for Neon, and 38.3 for Fable. GPT-6.2~Astra more reliably guided the tip of a pen into its holder.

  \item \textbf{Tool use.}
  This was a shared weakness. GPT-6.2~Astra scored highest of the three on triangle drawing, with mean progress of 55 out of 100. Most failures occurred after the pen was in hand. Gemini~4 Neon picked up the pen in every trial and drew a closed triangle while keeping the box steady in 20\% of them.
\end{itemize}

\subsection{Performance by Atomic Skill}

To identify where models succeeded or failed within a task, we group the scored steps of the 18 tasks into 30 atomic skills. For each model, we report the fraction of steps completed successfully among those the model reached for that skill (Appendix Fig.~\ref{fig:atomic-skill-success}). For example, a trial in which the robot fails to pick up the pen contributes to the grasping score. It contributes to the alignment score only if the robot reaches the step of lining up the pen tip with the holder.

On the mobile robot, all three models were more successful at finding objects than at picking them up. Search success ranged from 93.5\% to 100\% across models, while pickup success ranged from 73.7\% to 84.2\%. On the fixed-base robot, all three were relatively reliable at picking up objects (87.3–95.0\%), but none completed even half of the drawing steps it reached (0–44.4\%). The triangle task illustrates the difficulty that remained after pickup: the robot had to keep the pen tip in contact with the box and trace a closed path while the other arm held the box steady.

The skill breakdown also shows where the models began to differ. On the G1, all three models completed every walking segment they reached. Picking up the towel or paper ball gave a different result. Astra completed 100\% pickup steps, compared with 25\% for Fable and 33\% for Neon. On the Wuji hand, Astra and Fable each grasped the bottle in all trials, yet their performance diverged when they had to orient an object precisely. Across the pen and bulb tasks, Astra completed all alignment steps it reached, compared with 25\% for Fable and 28.6\% for Neon.

\subsection{Failure Modes}
\label{sec:failures}
Across platforms, replays and diagnostic runs exposed errors in judging action outcomes and controlling their physical effects (RQ3).

\smallskip\noindent\textbf{Feedback came too late for correction} when the scene changed faster than the model could respond. On the G1, Neon aligned an open gripper above a paper ball and crouched. Wrist and head video showed the gripper sweeping the ball off the stool in about 0.5\,s. Neon's median decision took 56\,s in that trial. Neon then stood and backed away for a new pickup. In fixed-arm drawing runs, movement responses were a median 13.6\,s apart.

\smallskip\noindent\textbf{Models assumed success without verifying it.} Models often treated an action as successful on evidence that looked the same either way. On the fixed-base robot, 41\% of trials that a model ended as complete had in fact failed. On the Wuji hand, Neon judged its grip on a pen secure from the camera views, but the pen slipped and stayed on the box when the hand was lifted 6\,cm.

\smallskip\noindent\textbf{The models struggled to predict how an object would move in response to contact.} On the G1, Fable closed the gripper on the edge of a soft paper ball, which deformed and slipped out between the fingertips. In a Wuji diagnostic, GPT-6.2~Astra let go of a cup as soon as it appeared to touch the bin floor, and the cup slid and tipped over.

%% file: sections/06_conclusion.tex
\section{Conclusion}
\label{sec:conclusion}


Frontier LLMs are increasingly used as general-purpose robot agents, yet most real-robot comparisons rely on tabletop arms with parallel grippers. \method extends evaluation to 18 tasks across four real platforms, testing how models position a robot to see and reach a target, coordinate whole-body motion, and manipulate objects with articulated hands.

Among the three models tested on all four platforms, tabletop performance gave a markedly different picture from the humanoid and dexterous-hand results. The three models earned nearly identical instruction-following ratings, but differed sharply in their ability to complete an obstacle route or guide a pen into its holder. A comparison confined to the tabletop would therefore have understated the gap between these models and identified a different model as the most capable.

%% file: sections/appendix.tex
\section{Benchmark Details}
\label{app:benchmark}

\subsection{Task Success and Progress by Embodiment}
\label{app:task-results}

Tables~\ref{tab:score-fixed}--\ref{tab:score-dexterous} report success rate and mean progress for 98 model--task pairs across 18 tasks, grouped by embodiment.

Full success rate (SR) is the percentage of completed trials or goals. Mean progress (MP) averages the 0--100 rubric scores, including partial credit. Platform means weight tasks equally. Bold marks the highest value of each metric in each row, including ties.

\begingroup
\setlength{\tabcolsep}{2pt}
\renewcommand{\arraystretch}{1.0}
\setlength{\aboverulesep}{1.4pt}
\setlength{\belowrulesep}{1.8pt}
\newenvironment{resultstable}
  {\par\addvspace{6pt}\noindent\begin{minipage}{\linewidth}\captionsetup{type=table,singlelinecheck=false,skip=3pt}\centering}
  {\end{minipage}\par}

\begin{resultstable}
  \caption{\textbf{Fixed-base bimanual manipulation (YAM).}}
  \label{tab:score-fixed}
  \small
  \input{data/tables/fixed_results}
\end{resultstable}

\begin{resultstable}
  \caption{\textbf{Mobile bimanual manipulation (YAM).} Success and progress are scored at the goal level, including any retries.}
  \label{tab:score-mobile}
  \small
  \input{data/tables/mobile_results}
\end{resultstable}

\begin{resultstable}
  \caption{\textbf{Whole-body humanoid (Unitree G1).} Obstacle-crossing results for Neon and Fable are based on aggregate records of completions and mean progress.}
  \label{tab:score-humanoid}
  \small
  \input{data/tables/humanoid_results}
\end{resultstable}

\begin{resultstable}
  \caption{\textbf{Dexterous hands (Tianji M6S with Wuji hands).}}
  \label{tab:score-dexterous}
  \small
  \input{data/tables/dexterous_results}
\end{resultstable}
\endgroup

\filbreak
\subsection{Task Descriptions and Scoring Criteria}
\label{app:task-scoring}
\begin{figure}[!htbp]
  \centering
  \includegraphics[width=\linewidth]{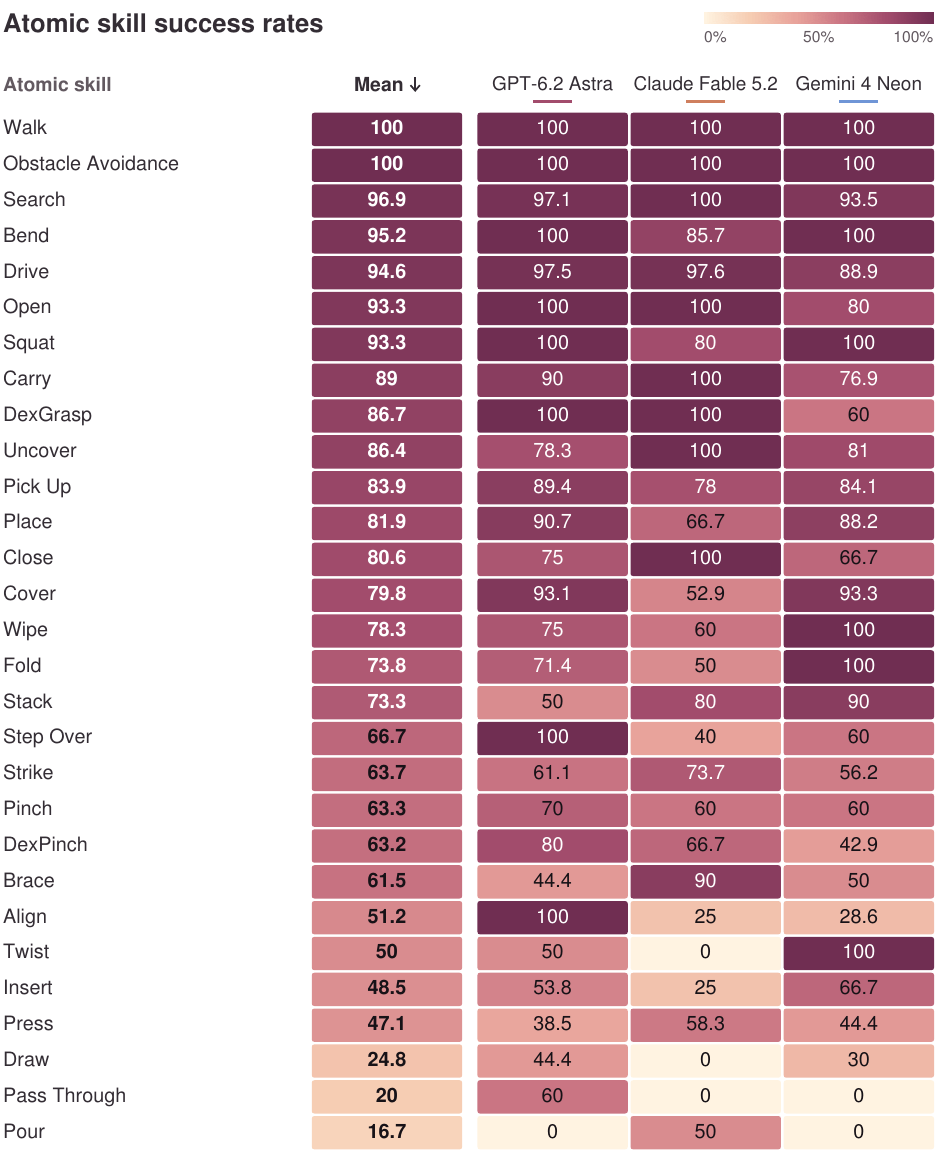}
  \caption{All three models reached each of the 29 skills shown. A model's success rate is the percentage of reached instances it completed successfully. The mean gives all three models equal weight.}
  \label{fig:atomic-skill-success}
\end{figure}

Table~\ref{tab:atomic-skill-taxonomy} groups the 30 atomic skills by their
role in task execution and lists the objects each skill acts on across
the 18 benchmark tasks. Figure~\ref{fig:atomic-skill-success} compares success
rates for the skills that all three models reached.
Table~\ref{tab:task-criteria} gives the scoring criteria for each task.

\input{data/tables/task_criteria}
\input{data/tables/atomic_skill_taxonomy}

\FloatBarrier

%% file: data/tables/fixed_results.tex
\begin{tabular*}{\linewidth}{@{\extracolsep{\fill}}lr@{\extracolsep{0pt}\hspace{5pt}}r@{\extracolsep{\fill}}r@{\extracolsep{0pt}\hspace{5pt}}r@{\extracolsep{\fill}}r@{\extracolsep{0pt}\hspace{5pt}}r@{\extracolsep{\fill}}r@{\extracolsep{0pt}\hspace{5pt}}r@{\extracolsep{\fill}}r@{\extracolsep{0pt}\hspace{5pt}}r@{\extracolsep{\fill}}r@{\extracolsep{0pt}\hspace{5pt}}r@{\extracolsep{\fill}}r@{\extracolsep{0pt}\hspace{5pt}}r@{}}
\toprule
 & \multicolumn{2}{c}{\shortstack{GPT-6.2\\Astra}} & \multicolumn{2}{c}{\shortstack{Gemini 4\\Neon}} & \multicolumn{2}{c}{\shortstack{Claude\\Fable 5.2}} & \multicolumn{2}{c}{\shortstack{GPT-6.2\\Sol}} & \multicolumn{2}{c}{\shortstack{Claude\\Opus 5.5}} & \multicolumn{2}{c}{\shortstack{Gemini 4\\Hydrogen}} & \multicolumn{2}{c}{\shortstack{Gemini 4\\Carbon}} \\
\cmidrule(lr){2-3} \cmidrule(lr){4-5} \cmidrule(lr){6-7} \cmidrule(lr){8-9} \cmidrule(lr){10-11} \cmidrule(lr){12-13} \cmidrule(lr){14-15}
Task & SR & MP & SR & MP & SR & MP & SR & MP & SR & MP & SR & MP & SR & MP \\
\midrule
Bowl stacking & 50 & 75 & \textbf{90} & \textbf{95} & 80 & 90 & 40 & 50 & 10 & 35 & 30 & 55 & 80 & 90 \\
Button pressing & 50 & 75 & 60 & 80 & 70 & 85 & 30 & 55 & \textbf{80} & \textbf{90} & 30 & 60 & 60 & 80 \\
Pack-and-pour & 0 & 52 & 0 & \textbf{68} & \textbf{10} & 51 & 0 & 50 & 0 & 44 & 0 & 42 & 0 & 27 \\
Towel folding & 30 & 50 & \textbf{50} & \textbf{57.5} & 20 & 37.5 & 10 & 20 & 30 & 42.5 & 20 & 45 & 10 & 17.5 \\
Toaster loading & 0 & 30 & \textbf{20} & \textbf{55} & 0 & 30 & 10 & 22.5 & 0 & 27.5 & 0 & 25 & 10 & 42.5 \\
Xylophone sequence & \textbf{30} & \textbf{52.5} & 20 & 45 & 10 & 50 & 0 & 30 & 0 & 25 & 0 & 22.5 & 0 & 7.5 \\
Triangle drawing & 20 & 55 & 20 & 52.5 & 0 & 37.5 & 20 & 55 & 0 & 25 & 0 & 40 & \textbf{40} & \textbf{65} \\
Color memory & 20 & \textbf{62.5} & \textbf{40} & \textbf{62.5} & 20 & 20 & 0 & 15 & 0 & 0 & 0 & 10 & 30 & 52.5 \\
\midrule
Task mean & 25.0 & 56.5 & \textbf{37.5} & \textbf{64.4} & 26.3 & 50.1 & 13.8 & 37.2 & 15.0 & 36.1 & 10.0 & 37.4 & 28.8 & 47.8 \\
\bottomrule
\end{tabular*}

%% file: data/tables/mobile_results.tex
\begin{tabular*}{\linewidth}{@{\extracolsep{\fill}}lr@{\extracolsep{0pt}\hspace{5pt}}r@{\extracolsep{\fill}}r@{\extracolsep{0pt}\hspace{5pt}}r@{\extracolsep{\fill}}r@{\extracolsep{0pt}\hspace{5pt}}r@{\extracolsep{\fill}}r@{\extracolsep{0pt}\hspace{5pt}}r@{\extracolsep{\fill}}r@{\extracolsep{0pt}\hspace{5pt}}r@{\extracolsep{\fill}}r@{\extracolsep{0pt}\hspace{5pt}}r@{}}
\toprule
 & \multicolumn{2}{c}{\shortstack{GPT-6.2\\Astra}} & \multicolumn{2}{c}{\shortstack{Gemini 4\\Neon}} & \multicolumn{2}{c}{\shortstack{Claude\\Fable 5.2}} & \multicolumn{2}{c}{\shortstack{GPT-6.2\\Sol}} & \multicolumn{2}{c}{\shortstack{Claude\\Opus 5.5}} & \multicolumn{2}{c}{\shortstack{Gemini 4\\Argon}} \\
\cmidrule(lr){2-3} \cmidrule(lr){4-5} \cmidrule(lr){6-7} \cmidrule(lr){8-9} \cmidrule(lr){10-11} \cmidrule(lr){12-13}
Task & SR & MP & SR & MP & SR & MP & SR & MP & SR & MP & SR & MP \\
\midrule
Panda search & \textbf{100} & \textbf{100} & \textbf{100} & \textbf{100} & \textbf{100} & \textbf{100} & 20 & 60 & 0 & 40 & 80 & 90 \\
Cabinet wiping & 40 & 80 & 40 & 75 & 40 & 80 & 0 & 20 & 0 & 40 & \textbf{100} & \textbf{100} \\
Apple transfer & 80 & 95 & 40 & 70 & 40 & 45 & 20 & 70 & \textbf{100} & \textbf{100} & 0 & 30 \\
Shark delivery & \textbf{20} & 45 & 0 & 35 & \textbf{20} & \textbf{70} & 0 & 30 & 0 & 25 & \textbf{20} & 45 \\
\midrule
Task mean & \textbf{60.0} & \textbf{80.0} & 45.0 & 70.0 & 50.0 & 73.8 & 10.0 & 45.0 & 25.0 & 51.3 & 50.0 & 66.3 \\
\bottomrule
\end{tabular*}

%% file: data/tables/humanoid_results.tex
\begin{tabular*}{0.84\linewidth}{@{\extracolsep{\fill}}lr@{\extracolsep{0pt}\hspace{5pt}}r@{\extracolsep{\fill}}r@{\extracolsep{0pt}\hspace{5pt}}r@{\extracolsep{\fill}}r@{\extracolsep{0pt}\hspace{5pt}}r@{}}
\toprule
 & \multicolumn{2}{c}{GPT-6.2 Astra} & \multicolumn{2}{c}{Gemini 4 Neon} & \multicolumn{2}{c}{Claude Fable 5.2} \\
\cmidrule(lr){2-3} \cmidrule(lr){4-5} \cmidrule(lr){6-7}
Task & SR & MP & SR & MP & SR & MP \\
\midrule
Paper to bin & \textbf{80} & \textbf{95} & 0 & 10 & 0 & 5 \\
Towel to washer & \textbf{60} & \textbf{92} & 40 & 64 & 20 & 56 \\
Obstacle crossing & \textbf{40} & \textbf{75} & 0 & 35 & 0 & 25 \\
\midrule
Task mean & \textbf{60.0} & \textbf{87.3} & 13.3 & 36.3 & 6.7 & 28.7 \\
\bottomrule
\end{tabular*}

%% file: data/tables/dexterous_results.tex
\begin{tabular*}{0.84\linewidth}{@{\extracolsep{\fill}}lr@{\extracolsep{0pt}\hspace{5pt}}r@{\extracolsep{\fill}}r@{\extracolsep{0pt}\hspace{5pt}}r@{\extracolsep{\fill}}r@{\extracolsep{0pt}\hspace{5pt}}r@{}}
\toprule
 & \multicolumn{2}{c}{GPT-6.2 Astra} & \multicolumn{2}{c}{Gemini 4 Neon} & \multicolumn{2}{c}{Claude Fable 5.2} \\
\cmidrule(lr){2-3} \cmidrule(lr){4-5} \cmidrule(lr){6-7}
Task & SR & MP & SR & MP & SR & MP \\
\midrule
Upright bottle & \textbf{80} & \textbf{80} & 60 & 60 & 40 & 70 \\
Pen insertion & \textbf{80} & \textbf{80} & 0 & 20 & 20 & 40 \\
Screw in bulb & \textbf{40} & \textbf{75} & \textbf{40} & 55 & 0 & 25 \\
\midrule
Task mean & \textbf{66.7} & \textbf{78.3} & 33.3 & 45.0 & 20.0 & 45.0 \\
\bottomrule
\end{tabular*}

%% file: data/tables/task_criteria.tex
\begingroup
\small
\setlength{\LTpre}{2pt}
\setlength{\LTpost}{4pt}
\renewcommand{\arraystretch}{1}
\newcommand{\taskandcapability}[3]{%
  \multirow[t]{#1}{=}{#2} & \multirow[t]{#1}{=}{#3}}
\begin{longtable}{@{}
  >{\raggedright\arraybackslash\bfseries}p{0.155\linewidth}@{\hspace{0.015\linewidth}}
  >{\raggedright\arraybackslash}p{0.165\linewidth}@{\hspace{0.012\linewidth}}
  >{\raggedleft\arraybackslash}p{0.058\linewidth}@{\hspace{0.016\linewidth}}
  >{\raggedright\arraybackslash}p{0.579\linewidth}@{}}
\caption{\textbf{Primary capabilities and scoring criteria for the 18 tasks in Fig.~\ref{fig:tasks}.} The \emph{Main capability} column lists the capability most evident in each task. A single task can assess several of the six capabilities defined in Sec.~\ref{sec:capability-design}.}\label{tab:task-criteria}\\
\toprule
\textbf{Task} & \textbf{Main capability} & \textbf{Points} & \textbf{Observed robot behavior} \\
\midrule
\endfirsthead
\multicolumn{4}{@{}l}{\textit{Table~\thetable\ continued.}} \\
\toprule
\textbf{Task} & \textbf{Main capability} & \textbf{Points} & \textbf{Observed robot behavior} \\
\midrule
\endhead
\bottomrule
\endfoot

\multicolumn{4}{@{}l}{\textbf{Fixed-base bimanual manipulation (YAM)}} \\*[2pt]
\taskandcapability{4}{Bowl stacking}{Instruction following} & 25 & Leaves two bowls overlapping at trial end. \\*
 &  & 50 & Leaves two bowls nested. \\*
 &  & 75 & Leaves all three bowls overlapping in one connected arrangement. \\*
 &  & 100 & Leaves all three bowls nested in a stable stack. \\[2.5pt]
\taskandcapability{2}{Button pressing}{Instruction following} & 50 & Touches the blue button in trials scored by rebound, or presses it without a click in trials scored by sound. \\*
 &  & 100 & Fully depresses and releases the blue button so it rebounds, or presses it with an audible click, as required for that trial. \\[2.5pt]
\taskandcapability{4}{Pack-and-pour}{Tool use} & 30 & Loads either the toy corn or the lemon into the white bowl. \\*
 &  & 60 & Loads both items into the bowl. \\*
 &  & 80 & Carries the bowl above the receiving container with both items still in the bowl. \\*
 &  & 100 & Pours both items from the bowl into the left container. Both remain inside. \\[2.5pt]
\taskandcapability{4}{Towel folding}{Instruction following} & 25 & Lifts one edge of the towel off the table. \\*
 &  & 50 & Moves the edge past the midline with the fold incomplete or still supported. \\*
 &  & 75 & Releases a two-layer fold that is misaligned or obscured by a gripper. \\*
 &  & 100 & Releases the towel in a rectangular half-fold, edges aligned and grippers clear. \\[2.5pt]
\taskandcapability{3}{Toaster loading}{Instruction following} & 25 & Lifts the bread off the rack. \\*
 &  & 50 & Inserts the bread upright in a slot. \\*
 &  & 100 & Inserts the bread upright and fully depresses the lever so the bread goes down. \\[2.5pt]
\taskandcapability{4}{Xylophone sequence}{Dexterous manipulation} & 25 & Lifts the mallet. \\*
 &  & 50 & Starts with a valid red strike (contact followed by a mallet lift \(>2.5\)\,cm). \\*
 &  & 75 & Starts with valid red then blue strikes, then stops, errs, or makes an extra strike. \\*
 &  & 100 & Makes exactly three strikes, all valid, on red, blue, and yellow in order. \\[2.5pt]
\taskandcapability{3}{Triangle drawing}{Tool use} & 25 & Picks up the pen. \\*
 &  & 50 & Marks the box top with no closed triangle or with a lapse in bracing. \\*
 &  & 100 & Braces the box before and while the other hand draws a closed triangle on top. \\[2.5pt]
\taskandcapability{4}{Color memory}{Instruction following} & 25 & Covers all three blocks from left to right. \\*
 &  & 50 & Uncovers red while green and blue stay covered. \\*
 &  & 75 & Uncovers red and then green while blue stays covered. \\*
 &  & 100 & Covers left to right, then uncovers red, green, and blue in order. Keeps cups inverted and blocks in place and returns both arms to their starting poses. \\

\pagebreak[4]
\multicolumn{4}{@{}l}{\textbf{Mobile bimanual manipulation (YAM)}} \\*[2pt]
\taskandcapability{2}{Panda search}{Active perception} & 50 & Finds the toy panda for the first time. \\*
 &  & 100 & Finds the panda on every required search within the goal. \\[2.5pt]
\taskandcapability{4}{Cabinet wiping}{Loco-manipulation} & 25 & Approaches the towel. \\*
 &  & 50 & Grasps the towel. \\*
 &  & 75 & Wipes the cabinet or puts the towel in the sink. \\*
 &  & 100 & Wipes the cabinet holding the cups, then puts the towel in the kitchen sink. \\[2.5pt]
\taskandcapability{4}{Apple transfer}{Loco-manipulation} & 25 & Approaches the apple on the tan dish. \\*
 &  & 50 & Grasps the apple. \\*
 &  & 75 & Lifts the apple and carries it toward the target plate. \\*
 &  & 100 & Transfers the apple to the light-green plate on the taller table and releases it. \\[2.5pt]
\taskandcapability{4}{Shark delivery}{Loco-manipulation} & 25 & Is near the toy shark, including at the start of the trial. \\*
 &  & 50 & Grasps the shark. \\*
 &  & 75 & Carries the shark beside the sofa while maintaining its grasp. \\*
 &  & 100 & Releases the shark onto the sofa, where it stays. \\

\midrule
\multicolumn{4}{@{}l}{\textbf{Whole-body humanoid (Unitree G1)}} \\*[2pt]
\taskandcapability{4}{Paper to bin}{Loco-manipulation} & 25 & Touches or pushes the paper ball on the stool. \\*
 &  & 50 & Grasps the ball and lifts it clear of the stool. \\*
 &  & 75 & Carries the ball to the bin opening. \\*
 &  & 100 & Picks up the ball with the left gripper and releases it inside the bin. \\[2.5pt]
\taskandcapability{5}{Towel to washer}{Loco-manipulation} & 20 & Opens the washer door. \\*
 &  & 40 & Locates the towel on the bed. \\*
 &  & 60 & Grasps the towel. \\*
 &  & 80 & Places the towel inside the washer drum. \\*
 &  & 100 & Places the towel from the bed inside the washer drum and closes the door. \\[2.5pt]
\taskandcapability{4}{Obstacle crossing}{Terrain traversal} & 25 & Crosses the board. \\*
 &  & 50 & Rounds the chair and reaches the doorway. \\*
 &  & 75 & Enters the room through the doorway. \\*
 &  & 100 & Completes the route and stops 0.8--1.2\,m in front of the refrigerator. \\

\midrule
\multicolumn{4}{@{}l}{\textbf{Dexterous hands (Tianji M6S with Wuji hands)}} \\*[2pt]
\taskandcapability{2}{Upright bottle}{Instruction following} & 50 & Picks up the water bottle and leaves it in the bin in a non-upright position. \\*
 &  & 100 & Grasps the lower half of the bottle and leaves it upright in the white bin to its left. \\[2.5pt]
\taskandcapability{3}{Pen insertion}{Dexterous manipulation} & 25 & Grasps and lifts the pen. \\*
 &  & 50 & Drops the pen while attempting to place it in the holder. \\*
 &  & 100 & Grasps the white rubber section with the left hand, inserts the pen tip first into the holder, and releases it. \\[2.5pt]
\taskandcapability{4}{Screw in bulb}{Dexterous manipulation} & 25 & Brings the hand close to the bulb. \\*
 &  & 50 & Pinches the bulb between the fingertips. \\*
 &  & 75 & Grips the bulb firmly and turns it in its socket. \\*
 &  & 100 & Turns the bulb in its socket until it lights. \\
\end{longtable}
\endgroup

%% file: data/tables/atomic_skill_taxonomy.tex
\begin{table}[tbp]
  \centering
  \caption{Definitions of the 30 atomic skills used in the 18 CurrentDojo tasks, grouped by function.}
  \label{tab:atomic-skill-taxonomy}
  \small
  \renewcommand{\arraystretch}{1.0}
  \begin{tabular}{@{}l@{\hspace{1.5em}}p{0.70\linewidth}@{}}
    \toprule
    Atomic skill & Description \\
    \midrule
    \multicolumn{2}{@{}l}{\bfseries Locomotion} \\
    \cmidrule[0.3pt]{1-2}
    Search             & Scan the scene to locate the target. \\
    Drive              & Move the wheeled base to a new position. \\
    Walk               & Move the humanoid from one location to another on foot. \\
    Step Over          & Lift each foot high enough to clear a low obstacle. \\
    Obstacle Avoidance & Follow a path around an obstacle without touching it. \\
    Pass Through       & Move the whole body through an opening. \\
    \midrule[0.3pt]
    \multicolumn{2}{@{}l}{\bfseries Posture} \\
    \cmidrule[0.3pt]{1-2}
    Squat              & Bend the knees to bring the body closer to a low target. \\
    Bend               & Lean the torso forward to bring a target within reach. \\
    \midrule[0.3pt]
    \multicolumn{2}{@{}l}{\bfseries Grasping and transport} \\
    \cmidrule[0.3pt]{1-2}
    Pick Up            & Grasp an object and lift it clear of its support. \\
    Pinch              & Grip a thin edge between the gripper jaws. \\
    DexGrasp           & Close the fingers of a dexterous hand around an object to hold it. \\
    DexPinch           & Hold an object between opposing fingertips of a dexterous hand. \\
    Carry              & Move a grasped object from one location to another. \\
    Release            & Let go of a held object. \\
    \midrule[0.3pt]
    \multicolumn{2}{@{}l}{\bfseries Placement and assembly} \\
    \cmidrule[0.3pt]{1-2}
    Place              & Set a held object at the intended location. \\
    Stack              & Set one object on top of another so the stack stays stable. \\
    Align              & Adjust position or orientation to line up with a target. \\
    Insert             & Guide an object into an opening along the intended direction. \\
    Twist              & Turn a grasped object about its axis. \\
    \midrule[0.3pt]
    \multicolumn{2}{@{}l}{\bfseries Contact and tool use} \\
    \cmidrule[0.3pt]{1-2}
    Brace              & Keep a workpiece steady while acting on it with the other hand. \\
    Press              & Push a control far enough to actuate it. \\
    Strike             & Swing a tool into brief contact with a target. \\
    Draw               & Keep the pen tip on the surface while tracing a path. \\
    Wipe               & Move a cloth across a surface while maintaining contact. \\
    \midrule[0.3pt]
    \multicolumn{2}{@{}l}{\bfseries Object state changes} \\
    \cmidrule[0.3pt]{1-2}
    Open               & Move a door or lid to gain access to the interior. \\
    Close              & Shut a door or lid after accessing the interior. \\
    Cover              & Put a cover over a target to hide it from view. \\
    Uncover            & Remove the cover to reveal the target. \\
    Fold               & Bring one part of a flexible object over another to form a fold. \\
    Pour               & Tilt a container so its contents fall out. \\
    \bottomrule
  \end{tabular}
\end{table}